\documentclass{IEEEtran}
\usepackage{amsmath,bm,amsfonts,amssymb}
\usepackage{graphicx}
\usepackage{caption}
\usepackage{subcaption}
\usepackage{booktabs}
\usepackage{url}
\usepackage{balance}
\usepackage[dvipsnames]{xcolor}
\usepackage[colorlinks,linkcolor=blue,citecolor=magenta,urlcolor=teal]{hyperref}
\usepackage[noadjust]{cite}
\usepackage{multirow} 
 
\usepackage{tikz}
\usetikzlibrary{arrows.meta, positioning, calc, patterns}
\definecolor{biofill}{HTML}{E1F5EE}\definecolor{biodraw}{HTML}{0F6E56}
\definecolor{fcfill}{HTML}{EEEDFE}\definecolor{fcdraw}{HTML}{534AB7}
\definecolor{sidfill}{HTML}{FAEEDA}\definecolor{siddraw}{HTML}{854F0B}
\tikzset{
  >={Latex[length=2.4mm]},
  node distance = 6mm and 10mm,
  io/.style   = {font=\sffamily, align=center},
  pbox/.style = {draw, rounded corners=2pt, line width=0.5pt, minimum height=9mm,
                 inner xsep=5pt, align=center, font=\sffamily\small},
  bio/.style  = {pbox, fill=biofill, draw=biodraw, text=biodraw, minimum width=18mm},
  fc/.style   = {pbox, fill=fcfill,  draw=fcdraw,  text=fcdraw,  minimum width=22mm},
  sid/.style  = {pbox, fill=sidfill, draw=siddraw, text=siddraw, minimum width=14mm},
  base/.style = {pbox, fill=black!4, draw=black!45, text=black!70, minimum width=20mm},
  bbox/.style = {pbox, draw=black!60, pattern=north east lines, pattern color=black!35, minimum width=20mm},
  flow/.style = {->, line width=0.5pt},
  note/.style = {font=\sffamily\footnotesize, align=center},
}
 
\graphicspath{ {./images/} }
 
\begin{document}
 



\title{A System Identification Approach to Analyzing T-Wave Amplitude Heart Rate Adaptation: A Case Study in Myocardial Infarction Detection}

\author{Sajjad~Karimi, Zuzana~Koscova, Qiao~Li, 
Gari~D.~Clifford,~\IEEEmembership{Fellow,~IEEE,} Viola~Vaccarino,\\ Amit~J.~Shah, and~Reza~Sameni\textsuperscript{*},~\IEEEmembership{Senior~Member,~IEEE}%
\thanks{S.~Karimi, Z.~Koscova, Q.~Li, and R.~Sameni are with the Dept. of Biomedical Informatics, Emory University School of Medicine, Atlanta, GA, USA. A.~J.~Shah and V.~Vaccarino are with the Dept. of Medicine (Cardiology), Emory University School of Medicine, and the Dept. of Epidemiology, Rollins School of Public Health, Emory University, Atlanta, GA, USA. G.~D.~Clifford is with the Dept. of Biomedical Engineering and the Dept. of Anesthesiology and Critical Care Medicine, Johns Hopkins University, Baltimore, MD, USA. R.~Sameni is also with the Dept. of Biomedical Engineering, Georgia Institute of Technology and Emory University, Atlanta, GA, USA. \textsuperscript{*}Corresponding author: R.~Sameni (e-mail: \url{rsameni@dbmi.emory.edu}).}%
}

\maketitle

\begin{abstract}

Ventricular repolarization, reflected in the electrocardiogram (ECG) T wave, is sensitive to ischemia and arrhythmic risk, making T-wave amplitude (T-amp) and morphology potentially useful markers for risk stratification in ischemic heart disease. However, T-wave morphology changes by heart rate, complicating its interpretation. For the QT interval, delayed adaptation to heart rate is well established as \textit{QT--RR hysteresis}; T-amp may exhibit similar heart-rate dependence, differing between exercise and recovery at the same rate, while a single average value cannot capture these dynamics. Further research is needed to understand how T-amp dynamic patterns contribute to risk, particularly in ambulatory ECG, where heart-rate trajectories significantly differ across subjects.
We formulate T-amp adaptation to heart rate as a subject-specific \emph{system-identification} problem. Using ambulatory Holter ECG, we train linear, LSTM, and Mamba sequence-to-sequence (Seq2Seq) models to predict per-beat T-amp from recent RR-interval history. Each trained model is then driven by a standardized stress-test heart rate sequence shared across subjects to extract subject-specific dynamic T-amp responses. These responses serve as subject-level features to classify post-myocardial-infarction (post-MI) patients versus controls. Models are developed on a post-MI/control cohort ($282$ training, $122$ held-out participants), externally tested on a second post-MI/control cohort ($388$ participants), and compared with non-dynamical T-amp features as a baseline. On the external cohort, all three dynamic models achieved significantly higher AUROC than the baseline model ($72.8\!-\!76.2\%$ vs.\ $66.8\%$, DeLong $p<0.05$), with no significant differences among dynamic models. 
These findings suggest that T-amp adaptation to heart rate can be used as a biologically interpretable phenotype for prospective evaluation.

\end{abstract}
 

\section{Introduction}
\label{sec:introduction}
 

The repolarization phase of the heart, reflected in the ST segment and T wave of the electrocardiogram (ECG), represents ventricular electrical recovery and is sensitive to ischemia, medications, and arrhythmogenic abnormalities~\cite{martin2022qt}. Repolarization biomarkers are therefore central to cardiac risk assessment. Beyond interval-based measures, T-wave morphology and amplitude provide complementary information about ventricular repolarization and its adaptation to changing physiological conditions. 

Former research has shown that ventricular repolarization does not respond instantaneously to changes in heart rate~\cite{pueyo2008dynamic,fossa2005dynamic}. This phenomenon has been studied extensively for the QT interval, which adapts gradually over tens of seconds and exhibits a history- and direction-dependent QT--RR relationship such that the same RR interval may correspond to different QT values during heart-rate acceleration and recovery, resulting in so-called \textit{hysteresis} effects between heart rate and QT intervals~\cite{pelchovitz2012qt,karimi2026qtdynamic}. This phenomenon is strongly subject-specific and is not fully captured by population-level static heart rate-correction formulas~\cite{malik2002relation,malik2008subject}. We have previously shown that heart rate-dependent repolarization changes during physical stress are accompanied by substantial changes in waveform morphology, including T-wave amplitude and width, with substantial inter-subject variability~\cite{karimi2024electromechanical}. By analogy with QT--RR hysteresis, these observations suggest that T-amp may also exhibit a subject-specific, history-dependent relationship with heart rate, which remains underexplored.

T-wave amplitude is a clinically informative descriptor of repolarization that is sensitive to heart rate and autonomic modulation of ventricular action potentials~\cite{okin2000principal,andersen2011robust}. The importance of this rate adaptation is further supported by studies showing that T-wave adjustment is impaired when a key potassium current in the heart is blocked by drugs, as well as in inherited and acquired long-QT syndrome~\cite{couderc2007impaired}. Unlike the QT interval, however, T-amp has no established framework for accounting for its heart-rate dependence. T-amp is commonly summarized by its average level, whereas T-wave alternans quantifies a distinct beat-to-beat variation in repolarization~\cite{verrier2011microvolt,Koscova2026}. Neither representation characterizes the slower, history-dependent adaptation of T-amp as heart rate rises and subsequently recovers. Consequently, the heart rate-adaptation dynamics of T-amp, including their memory, lag, and direction-dependent behavior, remain largely unexploited. 


This limitation becomes particularly important in ambulatory monitoring. Wearable and Holter ECG enable assessment beyond the resting clinic in free-living and daily-activity settings~\cite{bayoumy2021smart}, but subjects naturally experience different and uncontrolled heart-rate trajectories. Consequently, an averaged T-amp obtained from ambulatory ECG reflects not only the subject's underlying repolarization characteristics but also the heart-rate conditions encountered during the recording. This variability complicates direct cross-subject comparison and may obscure clinically relevant information when conventional T-amp measures are used as inputs to machine-learning risk models. A framework that learns each subject's heart rate-adaptation dynamics from their observed ECG and subsequently evaluates all subjects under a common heart-rate trajectory can provide a more standardized basis for comparison.

We hypothesize that the dynamics of T-amp adaptation to heart rate contain physiological information associated with prior MI that is not captured by conventional averaged T-amp. This is a clinically relevant test because dynamic repolarization measures have shown prognostic value after MI~\cite{rizas2019repolarization}. We use prior-MI discrimination as a retrospective benchmark for evaluating and prioritizing dynamic biomarker representations rather than as a proposed clinical diagnostic application. To test this hypothesis, we formulate T-amp heart-rate adaptation as a subject-specific \emph{system-identification} problem: for each subject, a sequence-to-sequence (Seq2Seq) model learns the mapping from recent RR-interval history to beat-wise T-amp from ambulatory Holter ECG, and the learned model is subsequently driven with a standardized RR trajectory shared across subjects. Evaluating all subjects under the same input separates intrinsic differences in T-amp adaptation from differences in the heart-rate trajectories encountered during ambulatory monitoring, providing a standardized basis for cross-subject comparison.

This work has three major contributions. First, we introduce a subject-specific system-identification framework for characterizing T-amp heart rate-adaptation dynamics from ambulatory ECG and use standardized RR-interval inputs to obtain directly comparable dynamic-response signatures across subjects. This is analogous to the notion of impulse and step-responses in system and control engineering, which serve as comparable signatures of systems. Second, we demonstrate that subject-specific beat-to-beat T-amp dynamics can be reconstructed consistently across cohorts, with comparable performance across linear, recurrent long short-term memory (LSTM), and selective state-space (Mamba) realizations. Third, using prior-MI status as a retrospective proof-of-concept benchmark, we show that standardized dynamic-response features contain more discriminative information than conventional averaged T-amp, thereby supporting prioritization of dynamic T-amp phenotyping for further physiological and prospective investigation. Together, these findings establish T-amp heart rate-adaptation dynamics as an interpretable and previously underused source of repolarization information and provide a general framework that can be extended to other heart rate-dependent ECG biomarkers and cardiovascular applications.

\section{Method}
\label{sec:method}
 
Fig.~\ref{fig:pipeline} summarizes the proposed framework. For each subject, a sequence-to-sequence (Seq2Seq) model learns the mapping from recent RR-interval history to per-beat T-amp from ambulatory Holter ECG. Each trained model is then driven by the same standardized RR trajectory to generate subject-specific dynamic responses under identical heart-rate conditions. These responses are used to derive comparable features for retrospective post-MI versus control classification. 
\begin{figure*}[tb]
\centering
\definecolor{biofill}{HTML}{E7EDF4}\definecolor{biodraw}{HTML}{1F3B5C}
\definecolor{fcfill}{HTML}{F2E6E8}\definecolor{fcdraw}{HTML}{6B2737}
\definecolor{sidfill}{HTML}{F6F0E1}\definecolor{siddraw}{HTML}{7D5B12}
\definecolor{risefill}{HTML}{F1DCCB}\definecolor{risedraw}{HTML}{94532A}
\definecolor{recfill}{HTML}{D6E1EE}\definecolor{recdraw}{HTML}{3A5F8A}
\definecolor{subjA}{HTML}{C39A3E}
\definecolor{subjB}{HTML}{7D5B12}
\definecolor{subjC}{HTML}{3A2A06}
\tikzset{
  sub/.style    = {draw=fcdraw, fill=white, text=fcdraw, rounded corners=1.5pt,
                   line width=0.4pt, font=\sffamily\scriptsize, align=center,
                   inner xsep=3pt, inner ysep=1.4pt, minimum width=28mm, minimum height=4.6mm},
  ax/.style     = {->, >={Stealth[length=1.3mm]}, line width=0.4pt, black!55},
  lbl/.style    = {font=\sffamily\scriptsize, text=black!70, inner sep=1pt, align=center},
  tlbl/.style   = {font=\sffamily\tiny, text=black!70, inner sep=0.5pt, align=center},
  arrlbl/.style = {font=\sffamily\scriptsize, text=black!70, inner sep=1pt, align=center},
  curve/.style  = {line width=0.75pt},
}
\newcommand{\btitle}[3]{\node[anchor=north, align=center, font=\sffamily\small, text=#2,
  inner sep=1.2pt] at ($(#1.north)+(0,-0.9mm)$) {#3};}
\newcommand{\beatpath}[1]{(#1-4.5,0) -- (#1-3.2,0)
  .. controls (#1-2.8,0.9) and (#1-2.0,0.9) .. (#1-1.6,0) -- (#1-1.0,0) -- (#1-0.7,-0.5)
  -- (#1-0.2,4.2) -- (#1+0.3,-1.0) -- (#1+0.6,0) -- (#1+1.4,0)
  .. controls (#1+2.0,2.6) and (#1+3.2,2.6) .. (#1+3.8,0) -- (#1+4.5,0)}

\begin{subfigure}{\textwidth}
\centering
\resizebox{\textwidth}{!}{%
\begin{tikzpicture}[node distance=5mm and 7mm]

\node[bio, minimum width=20mm, minimum height=25mm] (ecg) {};
\btitle{ecg}{biodraw}{\textbf{Holter ECG}}
\begin{scope}[shift={($(ecg.south)+(0,7.4mm)$)}, x=1mm, y=1mm]
  \draw[biodraw, line width=0.6pt] \beatpath{-4.4} -- \beatpath{4.4};
\end{scope}
\node[anchor=south, lbl, text=biodraw] at ($(ecg.south)+(0,0.8mm)$) {Lead II, 3--6\,h};

\node[bio, minimum width=34mm, minimum height=25mm, right=of ecg] (delin) {};
\btitle{delin}{biodraw}{\textbf{beat delineation}}
\begin{scope}[shift={($(delin.south)+(-1.6mm,8.0mm)$)}, x=1mm, y=1mm]
  \draw[biodraw!55, line width=0.55pt] \beatpath{-4.8} -- \beatpath{4.8};
  \fill[biodraw] (-5.0,4.2) circle (0.35mm) (4.6,4.2) circle (0.35mm);
  \draw[<->, >={Stealth[length=1.2mm]}, line width=0.4pt, black!70] (-5.0,5.6) -- (4.6,5.6)
        node[midway, above=0mm, tlbl] {$\mathrm{RR}_n$};
  \draw[siddraw, line width=0.5pt] (7.4,0) -- (7.4,1.95);
  \fill[siddraw] (7.4,1.95) circle (0.35mm);
  \node[tlbl, text=siddraw, anchor=west] at (7.9,2.0) {T-amp};
  \draw[siddraw, line width=0.4pt] (3.8,-1.3) -- (3.8,-2.1) -- (8.6,-2.1) -- (8.6,-1.3);
  \node[tlbl, text=siddraw, anchor=north] at (6.2,-2.2) {QT};
\end{scope}
\node[anchor=south, lbl, text=biodraw] at ($(delin.south)+(0,0.8mm)$) {beat-wise $\mathrm{RR}_n$, biomarker $b_n$};
\node[arrlbl, text=black!60, below=1.9mm of delin]
  {$b$: T-amp (this work), QT, ST, T-offset, \dots\\ or multimodal (BP, SpO$_2$, \dots)};

\node[bio, minimum width=36mm, minimum height=25mm, right=9mm of delin] (emb) {};
\btitle{emb}{biodraw}{\textbf{RR-history embedding}}
\begin{scope}[shift={($(emb.south)+(-0.5mm,8.0mm)$)}, x=1mm, y=1mm]
  \foreach \x in {-14,-13,...,12} \draw[black!30, line width=0.3pt] (\x,0) -- (\x,0.7);
  \draw[ax] (-14.8,0) -- (14.8,0);
  \draw[biodraw, line width=0.6pt] plot coordinates
    {(-13.6,3.4) (-11.2,3.7) (-9.0,3.1) (-6.6,2.5) (-4.6,2.0) (-2.8,1.7) (-1.1,1.55)
     (0.7,1.7) (2.7,2.15) (4.8,2.65) (7.1,3.05) (9.4,3.35) (12,3.5)};
  \foreach \x/\y in {-13.6/3.4,-11.2/3.7,-9.0/3.1,-6.6/2.5,-4.6/2.0,-2.8/1.7,-1.1/1.55,
                     0.7/1.7,2.7/2.15,4.8/2.65,7.1/3.05,9.4/3.35,12/3.5}
    \fill[biodraw] (\x,\y) circle (0.3mm);
  \draw[black!65, line width=0.4pt] (-13.6,4.8) -- (-13.6,5.4) -- (12,5.4) -- (12,4.8);
  \node[tlbl, above=-0.2mm] at (-0.8,6.0) {look-back $T=120$\,s};
  \draw[siddraw, dashed, line width=0.45pt] (12,-0.5) -- (12,4.4);
  \node[tlbl, text=siddraw, anchor=north] at (12,-0.6) {beat $n$};
  \node[tlbl, anchor=north west] at (-14.8,-0.6) {4\,Hz grid};
\end{scope}
\node[anchor=south, lbl, text=biodraw] at ($(emb.south)+(0,0.8mm)$)
  {resample at 4\,Hz: $\mathbf{x}^{(T)}_n\!\in\!\mathbb{R}^{480}$};

\node[fc, minimum width=34mm, minimum height=27mm, right=of emb] (seq) {};
\btitle{seq}{fcdraw}{\textbf{Seq2Seq model}\\[1.0pt]
  $\widehat{b}_n = \mathcal{F}\big(\mathbf{x}^{(T)}_n\big)$}
\node[sub, anchor=north] at ($(seq.north)+(0,-9.6mm)$) (lin) {Linear FIR, $\ell_1$-sparse};
\node[sub, below=0.9mm of lin]  (lstm)  {LSTM, 50 units};
\node[sub, below=0.9mm of lstm] (mamba) {Mamba, 2 blocks};

\node[fc, minimum width=30mm, minimum height=19mm, right=15mm of seq, draw=none, fill=none] (perc) {};
\foreach \d in {2,1}
  \node[fc, minimum width=30mm, minimum height=19mm, draw=fcdraw!45, fill=fcfill!70]
    at ($(perc.center)+(\d*0.9mm,\d*0.9mm)$) {};
\node[fc, minimum width=30mm, minimum height=19mm] at (perc.center) (per)
  {\textbf{identified}\\ \textbf{system} $\mathcal{F}_i$\\[1pt]
   {\scriptsize one per subject; its}\\[-1pt]
   {\scriptsize dynamic RR$\,\to b$ signature}};

\draw[flow] (ecg)   -- (delin);
\draw[flow] (delin) -- (emb) node[midway, above, arrlbl] {$\{\mathrm{RR}_k\}$};
\draw[flow] (emb)   -- (seq) node[midway, above, arrlbl] {$\mathbf{x}^{(T)}_n$};
\draw[flow] (seq)   -- (per) node[midway, above, arrlbl] {80\% train}
                             node[midway, below, arrlbl] {20\% val.};

\coordinate (tgt) at ($(delin.north)+(0,5.5mm)$);
\draw[dashed, line width=0.5pt, fcdraw] (delin.north) -- (tgt) -- (tgt -| seq.north)
     node[midway, above, arrlbl, text=fcdraw] {training target: measured $b_n$ (T-amp)};
\draw[flow, dashed, fcdraw] (tgt -| seq.north) -- (seq.north);

\node[arrlbl, text=black!60, below=1.2mm of seq]
  {Linear: all 481 taps fitted per subject $\cdot$ LSTM/Mamba: backbone pretrained on the MIMS2\\
   training pool (70\%) only, then frozen; 51-param read-out fitted per subject $\cdot$\\
   train on 80\% of each subject's beats, validated on the interleaved 20\%};
\end{tikzpicture}}
\caption{Subject-specific system identification to learn each patient's heart rate to biomarker (``$b$'') relationship from ambulatory Holter ECG.}
\label{fig:pipeline_a}
\end{subfigure}

\vspace{1mm}

\begin{subfigure}{\textwidth}
\centering
\resizebox{\textwidth}{!}{%
\begin{tikzpicture}[node distance=5mm and 7mm]

\node[bio, minimum width=38mm, minimum height=30mm] (tpl) {};
\btitle{tpl}{biodraw}{\textbf{unified RR input} $u(t)$}
\begin{scope}[shift={($(tpl.south west)+(6mm,10mm)$)}, x=1.4mm, y=0.1mm]
  \fill[risefill] (0,0) -- (3,40) -- (6,70) -- (9,90) -- (9,0) -- cycle;
  \fill[recfill]  (9,90) -- (10,50) -- (14,30) -- (19,0) -- cycle;
  \draw[ax] (0,0) -- (20.2,0);
  \draw[ax] (0,0) -- (0,102);
  \draw[black!80, line width=0.7pt] (0,0) -- (3,40) -- (6,70) -- (9,90) -- (10,50) -- (14,30) -- (19,0);
  \foreach \x/\y in {0/0,3/40,6/70,9/90,10/50,14/30,19/0} \fill[black!80] (\x,\y) circle (0.35mm);
  \foreach \x in {0,3,6,9,14,19} \node[tlbl, anchor=north] at (\x,-2) {\x};
  \node[tlbl, anchor=west] at (20.4,0) {min};
  \node[tlbl, anchor=east] at (-0.3,0)  {60};
  \node[tlbl, anchor=east] at (-0.3,90) {150};
  \node[tlbl, anchor=west] at (0.4,96)  {bpm};
  \node[tlbl, text=risedraw] at (4.3,14) {rising};
  \node[tlbl, text=recdraw]  at (13,11)  {recovery};
\end{scope}
\node[anchor=south, lbl, text=biodraw] at ($(tpl.south)+(0,0.7mm)$)
  {simulated stress test, 19\,min;\\ identical for all subjects};

\node[fc, minimum width=26mm, minimum height=18mm, right=16mm of tpl, draw=none, fill=none] (opc) {};
\foreach \d in {2,1}
  \node[fc, minimum width=26mm, minimum height=18mm, draw=fcdraw!45, fill=fcfill!70]
    at ($(opc.center)+(\d*0.9mm,\d*0.9mm)$) {};
\node[fc, minimum width=26mm, minimum height=18mm] at (opc.center) (op)
  {\textbf{identified}\\ \textbf{systems}\\[-1pt] $\mathcal{F}_1,\dots,\mathcal{F}_N$\\[1pt]
   {\scriptsize from (a)}};

\node[sid, minimum width=42mm, minimum height=38mm, right=9mm of op] (dyn) {};
\btitle{dyn}{siddraw}{\textbf{individualized responses}}
\begin{scope}[shift={($(dyn.south west)+(7mm,17.5mm)$)}, x=1.5mm, y=1mm]
  \fill[risefill] (0,0) rectangle (9,11.3);
  \fill[recfill]  (9,0) rectangle (19,11.3);
  \draw[black!45, dashed, line width=0.4pt] (9,0) -- (9,11.3);
  \draw[ax] (0,0) -- (20.2,0);
  \draw[ax] (0,0) -- (0,12.3);
  \foreach \x in {0,9,19} \node[tlbl, anchor=north] at (\x,-0.3) {\x};
  \node[tlbl, anchor=west] at (20.3,0) {min};
  \node[tlbl, rotate=90, anchor=south] at (-0.25,5.6) {$\widehat{b}_i(t)$};
  \draw[subjB, curve] plot[smooth, tension=0.6] coordinates
    {(0,8.6) (3,8.3) (6,7.1) (9,4.6) (10.6,3.3) (13,4.9) (16,6.9) (19,7.7)};
  \draw[subjC, curve, dashed] plot[smooth, tension=0.6] coordinates
    {(0,6.0) (3,5.8) (6,5.0) (9,3.0) (10.2,2.1) (13,2.9) (16,4.1) (19,4.9)};
  \draw[subjA, curve, dash pattern=on 2.2pt off 1pt on 0.6pt off 1pt] plot[smooth, tension=0.6] coordinates
    {(0,10.4) (3,10.0) (6,8.7) (9,7.2) (10,6.7) (13,8.0) (16,9.3) (19,9.9)};
  \node[tlbl, anchor=west, text=subjA] at (19.3,9.9) {$i{=}1$};
  \node[tlbl, anchor=west, text=subjB] at (19.3,7.7) {$i{=}2$};
  \node[tlbl, anchor=west, text=subjC] at (19.3,4.9) {$i{=}3$};
\end{scope}
\node[lbl, text=siddraw, anchor=south] at ($(dyn.south)+(0,9.4mm)$)
  {individualized response signature\\ of common duration};
\begin{scope}[shift={($(dyn.south west)+(7.5mm,4.5mm)$)}, x=1mm, y=1mm]
  \foreach \i in {0,...,18}
    \filldraw[fill=risefill, draw=risedraw, line width=0.25pt] (\i*0.7,0) rectangle (\i*0.7+0.7,2);
  \foreach \i in {19,...,38}
    \filldraw[fill=recfill, draw=recdraw, line width=0.25pt] (\i*0.7,0) rectangle (\i*0.7+0.7,2);
  \node[tlbl, text=risedraw, anchor=south] at (6.65,2.1) {19 rising};
  \node[tlbl, text=recdraw,  anchor=south] at (20.3,2.1) {20 recovery};
\end{scope}
\node[anchor=south, lbl, text=siddraw] at ($(dyn.south)+(0,0.7mm)$)
  {sample every 30\,s $\to\mathbf{z}_i\!\in\!\mathbb{R}^{39}$};

\node[base, minimum width=30mm, minimum height=16mm, right=of dyn] (clf)
  {\textbf{$\ell_2$-logistic}\\ \textbf{regression}\\[1pt]
   {\scriptsize train: MIMS2 pool (70\%)}\\[-1pt]
   {\scriptsize test: held-out $+$ MIMS3}};
\node[io, right=6mm of clf, font=\sffamily\small] (out)
  {post-MI\\[-1pt] vs.\ control\\[2pt]
   {\scriptsize \textit{(or other}}\\[-1pt] {\scriptsize \textit{repolarization-}}\\[-1pt] {\scriptsize \textit{related outcomes)}}};

\draw[flow] (tpl) -- (op)  node[midway, above, arrlbl] {same $u(t)$}
                            node[midway, below, arrlbl] {$\forall$ subjects};
\draw[flow] (op)  -- (dyn) node[midway, above, arrlbl] {$y_i(t)$};
\draw[flow] (dyn) -- (clf) node[midway, above, arrlbl] {$\mathbf{z}_i$};
\draw[flow] (clf) -- (out);

\end{tikzpicture}}
\caption{Drive every individualized model with the same standardized input, to extract individualized dynamic-responses for outcome classification.}
\label{fig:pipeline_b}
\end{subfigure}
\caption{Proposed framework. (a) Subject-specific Seq2Seq
models learn RR-to-T-amp dynamics from ambulatory Holter ECG. (b) A common
standardized RR input generates comparable dynamic-response features for
retrospective post-MI classification.}
\label{fig:pipeline}
\end{figure*}



 
\subsection{Cardiac Biomarker Responses to Heart Rate Dynamics}
\label{subsec:operator}
 
Classical heart-rate correction treats a repolarization biomarker as an instantaneous function of the current RR interval, and so assumes the biomarker responds to heart rate without delay or direction dependence. In practice, repolarization adapts gradually, and its value at a given heart rate differs between acceleration and recovery, which is a memory effect that a static, instantaneous mapping cannot represent. We therefore model per-beat T-amp $b_n$ as the output of a subject-specific dynamical system driven by the \emph{recent} RR history rather than the current beat alone,
\begin{equation}
b_n = \mathcal{F}(\mathbf{x}_n) + \varepsilon_n,
\label{eq:operator}
\end{equation}
where $\mathbf{x}_n$ is the recent RR window (i.e., the RR intervals within a look-back of length $T$ ending at beat $n$) and $\mathcal{F}$ is an unknown, finite-memory operator. This formulation explicitly captures \emph{cardiac memory}: the look-back window allows T-amp to reflect delayed, direction-dependent adaptation to heart-rate changes, which is not captured by a static correction formula. The operator is trained separately for each subject and then used as a simulator; driving the trained model with controlled RR inputs reveals subject-specific T-amp adaptation to changing heart rate.

\subsection{Sequence-to-Sequence Modeling}
\label{subsec:models}

The model $\mathcal{F}(\cdot)$ is evaluated using three complementary realizations: a \emph{linear} finite-impulse-response model, an \emph{LSTM} recurrent model, and a \emph{Mamba} selective state-space model~\cite{gu2023mamba}. The linear realization represents rate adaptation as a weighted combination of recent RR values and maps the recent RR window to the predicted T-amp $\widehat{b}_n$ (Fig.~\ref{fig:pipeline_a}), whereas the LSTM captures delayed adaptation through gated recurrent memory, and Mamba provides an efficient linear-time state-space representation with input-dependent state transitions. The two neural models are pretrained on training subjects to learn population-level RR-to-T-amp dynamics and are subsequently personalized to each subject, while the linear model is fitted directly to each subject's own beats; held-out and external subjects are excluded from pretraining to prevent data leakage. The fixed-length history embedding, model formulations, and training procedures are detailed next.


\subsubsection{RR history and embedding}
Per-beat T-amp is predicted from the recent heart-rate history preceding beat $n$. For a memory horizon of $T=120$\,s, we collect all RR intervals within the $120$\,s window ending at beat $n$. Because RR intervals occur at irregular, heart rate-dependent times, the number of samples in this window varies across beats and cannot be used directly as a fixed-size model input. We therefore represent the RR sequence as a continuous-time signal by linear interpolation between successive R-peak times and resample it on a regular $4$\,Hz grid. This yields a fixed-length input vector of length $M=\lfloor 4T\rfloor$, preserving the timing of recent heart-rate changes while providing a common input format for all models.
 
\subsubsection{Sequence-to-Sequence Models}
The biomarker is predicted as $\widehat{b}_n=\mathcal{F}(\mathbf{x}^{(T)}_n)$, where $\mathbf{x}^{(T)}_n$ denotes the fixed-length representation of the recent RR history. We consider three models for $\mathcal{F}(\cdot)$ with increasing learning capacity:
\begin{itemize}
\item \textit{Linear:} A finite-impulse-response (FIR) model,
$\widehat{b}_n=\mathbf{w}^{\top}\mathbf{x}^{(T)}_n + b_0$, with weight vector $\mathbf{w}\in\mathbb{R}^{M}$ and bias $b_0$, corresponding to one tap per resampled input sample. For $T=120$\,s, this gives $M=\lfloor 4T\rfloor=480$ taps and $481$ parameters per personalized model. The weights are estimated with an $\ell_1$ (LASSO) penalty, which induces a sparse impulse response and selects the most informative RR lags.
 
\item \textit{LSTM:} A single-layer LSTM with $50$ hidden units processes the resampled window, $\mathbf{h}_t=\Phi(\mathbf{x}^{(T)}_{n,t},\mathbf{h}_{t-1};\bm{\theta})$, followed by a linear read-out from the final hidden state, $\widehat{b}_n=\mathbf{W}\mathbf{h}_{T_{\!f}}+b_0$. The pretrained backbone has $10{,}651$ parameters. Only $51$ parameters of the read-out are fine-tuned per subject.
 
\item \textit{Mamba:} A selective structured state-space
network~\cite{gu2023mamba} ($d_{\mathrm{model}}=50$, $d_{\mathrm{state}}=16$, two blocks with a convolutional stem) whose input-dependent selective parameters,
$\mathbf{h}_t=\bar{\mathbf{A}}_t\mathbf{h}_{t-1}+\bar{\mathbf{B}}_t\mathbf{x}^{(T)}_{n,t}$,
$y_t=\mathbf{C}_t\mathbf{h}_t$, provide content-based
gating in linear time; after a final normalization, a linear read-out gives
$\widehat{b}_n=y_{T_{\!f}}$. The pretrained backbone has $60{,}751$ parameters. We only fine-tune $51$ parameters of the final layer per subject.

\end{itemize}

\subsubsection{Model parameter selection}

The three model families differ in how they are trained. The LSTM and Mamba models are pretrained on the $70\%$ MIMS2 training pool to learn population-level RR$\,\to\,$T-amp dynamics; pretraining uses only this pool, so the $30\%$ MIMS2 hold-out and the external MIMS3 cohort are excluded and never contribute to any shared weights. The LSTM is a single $50$-unit recurrent layer with a linear read-out ($10{,}651$ parameters); the Mamba model is a two-block selective state-space network ($d_{\mathrm{model}}=50$, $d_{\mathrm{state}}=16$) with a convolutional stem and a linear read-out ($60{,}751$ parameters). Each is personalized by a \emph{freeze-head} scheme: the pretrained backbone is frozen and only the final linear read-out ($50\!\to\!1$, $51$ parameters) is fine-tuned on each subject's own beats, adapting the shared dynamics to the individual with minimal free parameters and no cross-subject information sharing. The linear model requires no pretraining: it is a per-subject sparse ($\ell_1$/LASSO) finite-impulse-response fit with $\approx\!480$ weights, most driven to zero by the penalty. Thus the neural models carry $10.7$\,k and $60.8$\,k parameters but adapt only $51$ per subject, whereas the linear model fits all of its weights per subject.

The neural models are optimized with Adam (learning rates $10^{-3}$ for pretraining and $5\times10^{-4}$ for fine-tuning) under $\ell_2$ regularization, with batch sizes of $128$ and $256$. For all models, personalization uses an interleaved $20\%$ of each subject's beats (small blocks spread across the recording) for validation-based selection of the LASSO penalty and the fine-tuning stopping point, with at most $1000$ samples per subject.

\subsubsection{Memory horizon}
Our preliminary study showed that QT adaptation has finite memory of approximately one minute, with cross-condition prediction error saturating beyond a $120$\,s window~\cite{karimi2026qtdynamic}. We therefore fix the look-back window at $T=120$\,s throughout this work. 

\subsection{System Identification via a Standardized Input }
\label{subsec:input}
 

Every trained model is driven by the same standardized heart-rate trajectory, probing subject-specific repolarization dynamics under matched conditions. The Bruce protocol prescribes treadmill workload, not heart rate; we therefore retain only its $3$-min staging and use rounded anchors spanning a broad physiological range~\cite{hill2002exercise,fletcher2013exercise}. Heart rate rises from $60$\,bpm to $100$, $130$, and $150$\,bpm at $3$, $6$, and $9$\,min, matching reported graded-exercise responses~\cite{alvi2019severely,powell2022arrhythmia}, then falls to $110$ and $90$\,bpm at $1$ and $5$\,min after peak, spanning the fast and slow phases of heart-rate recovery~\cite{cole1999heartrate,pecanha2014hrr}, and returns to $60$\,bpm at $10$\,min as a closure condition, not a population estimate. The anchors are interpolated linearly in heart rate, converted as $\mathrm{RR}=60/\mathrm{HR}$, and resampled at $4$\,Hz over the resulting $19$\,min template. The model predicts T-amp at each beat along the trajectory (Fig.~\ref{fig:pipeline_b}). Tracing the predicted T-amp against RR separately for the rising (stress) and recovery phases reveals the subject's \emph{dynamic response}: in the absence of memory, the two phases coincide, whereas their separation (i.e., different T-amp values at the same heart rate during the rising and recovery phases) captures the magnitude and direction of rate adaptation. We summarize this response by sampling the predicted T-amp every $30$\,s along the input, yielding a personalized $39$-dimensional dynamic-response feature vector ($19$ rising, $20$ recovery).
 
\section{Evaluation}
\label{sec:experimental}
 
\subsection{Datasets}
\label{subsec:cohorts}
 
We analyzed two independent Holter ECG cohorts, \textit{Myocardial Infarction and Mental Stress 2 (MIMS2)} and \textit{Mental Stress and Myocardial Ischemia after MI (MIMS3)}, which comprise $418$ and $404$ participants, respectively. The cohorts were acquired using different lead configurations: MIMS2 used Leads~II and V1, whereas MIMS3 used the standard $12$ leads. Accordingly, all analyses were restricted to Lead~II, which is common to both cohorts and provides a reliable representation of ventricular repolarization.
 
MIMS2~\cite{vaccarino2018mental} served as the development cohort. It includes patients with prior MI (hospitalized for MI within the preceding $8$ months; age $\le 61$\,years) and community controls. After beat-quality screening (Section~\ref{subsec:preprocessing}), $404$ MIMS2 participants were retained and partitioned at the subject level, using random stratified sampling balanced on disease status (MI versus control), sex, and age (grouped into 10-year bins), into a $70\%$ training pool ($282$ participants: $210$ MI, $72$ control) and a $30\%$ hold-out evaluation subset ($122$ participants: $91$ MI, $31$ control) used only for final evaluation.
MIMS3 was used exclusively as an independent, subject-disjoint external test set ($388$ participants: $294$ MI, $94$ control). 
 
The MIMS2 and MIMS3 cohorts were sampled at $125$ and $128$\,Hz, respectively, for approximately $3$--$6$\,h per subject. In MIMS2, MI participants underwent both mental- and physical-stress recordings, whereas controls underwent only the mental-stress protocol. In MIMS3, all participants underwent only the mental-stress protocol. Accordingly, this study analyzed only the mental-stress recording, which is the protocol common to all subjects in both cohorts; this keeps the stress condition identical across the MI and control groups and excludes physical stress as a potential confound. In both cohorts, the mental stress test consisted of a 3-minute speech task. The MIMS2 hold-out subjects and all MIMS3 subjects were excluded from global pretraining, classifier training, and model selection, ensuring that both evaluation sets remained strictly external to model development.
 
\subsection{ECG Preprocessing and Biomarker Extraction}
\label{subsec:preprocessing}

 Lead II was analyzed because it has a prominent T wave for delineation and is available in both cohorts.
 To obtain finer temporal resolution for fiducial-point and QT-interval detection, each recording was resampled to $500$\,Hz for MIMS2 (from the original $125$\,Hz) and $512$\,Hz for MIMS3 (from the original $128$\,Hz). Baseline wander was removed using a moving-median/moving-average cascade~\cite{kazemnejad2024open}, and $60$\,Hz interference was attenuated with a zero-phase notch filter.
 
The R peaks were detected using the OSET long-recording detector~\cite{OSET3.14}. QRS onset and T-wave offset were identified using an LSIM-based fiducial detector~\cite{karimi2023tractablemle}. For each beat, we computed the RR interval, $\mathrm{RR}_n=t_n-t_{n-1}$; the QT interval, $\mathrm{QT}_n=\mathrm{T}^{\mathrm{off}}_n-\mathrm{QRS}^{\mathrm{on}}_n$; and the baseline-referenced T-wave peak amplitude, $\mathrm{T}^{\mathrm{amp}}_n$.
 
Beats were excluded if
$\mathrm{RR}_n\notin[0.3,2.0]$\,s,
or $\mathrm{QT}_n\notin[0.2,0.6]$\,s. Ectopic and low-quality beats were removed, and missing RR values were forward-filled. The remaining beats provided the per-beat repolarization biomarker for analysis.
 
\subsection{Training and Evaluation Protocol}
\label{subsec:protocol}
 
\subsubsection{Subject-Specific Model Training}
The RR$\,\to\,$T-amp operator is trained per subject. The two neural variants (LSTM and Mamba) are first pretrained on the $70\%$ MIMS2 training pool to capture population-level dynamics and then personalized to each subject by fine-tuning only their linear read-out head; the linear model uses no pretraining and is fit directly on each subject's own beats. Personalization is performed separately for \emph{every} subject, including hold-out and MIMS3 subjects, using only that subject's own beats, so no cross-subject information is shared; the hold-out and external subjects are excluded only from pretraining, not from personalization.

For validation, we hold out an interleaved $20\%$ of each subject's beats (small blocks distributed evenly across the recording) and fit each model on the remaining $80\%$; the interleaved layout ensures the validation set spans the subject's full range of operating conditions rather than a single epoch. This held-out set selects the LASSO penalty and the fine-tuning stopping point and provides the reconstruction error reported per subject. Per-subject reconstruction performance, summarized by the mean absolute error (MAE), is reported as an index of model fit.

 
\subsubsection{Post-MI Classification}
Post-MI classification is performed at the subject level, with prior-MI participants as the positive class and controls as the negative class. For each subject, we use the dynamic-response feature vector obtained from the standardized input (Section~\ref{subsec:input}), compared against the static baseline features. A logistic-regression classifier is trained and tuned exclusively on the $70\%$ MIMS2 training pool using subject-wise stratified cross-validation with nested grouped hyperparameter selection; feature standardization and clipping use only training-pool statistics. The fitted classifier was applied without further tuning to the MIMS2 hold-out and MIMS3 subjects. Pairwise AUROC differences were assessed using two-sided DeLong tests for correlated ROC curves~\cite{sun2014fast}, comparing each dynamic-response model with the average-T-amp baseline and the dynamic models with one another. 
 
\subsection{Baselines and Evaluation Metrics}
\label{subsec:baselines}
 
\subsubsection{Baseline features}
As a memoryless baseline, T-amp is summarized by its conventional single-value descriptor computed directly from the recorded beat series, without the identified dynamical model: the subject-averaged T-amp, which is the standard static summary used when no heart rate-correction formula is available. Sex is not used as an input feature; its potential confounding effect is examined separately through a sex-stratified analysis (Appendix~\ref{app:sex}).
 
\subsubsection{Classifier}
We evaluated three subject-level classifiers: logistic regression (LR), support-vector machine, and gradient-boosted trees (XGBoost). LR consistently gave the best and most stable performance, consistent with the known advantage of simpler models in the high-dimensional, low-sample regime typical of subject-level classification~\cite{van2014modern}. We therefore report an $\ell_2$-penalized LR classifier; sparsity in the dynamic-response features is instead induced upstream by the sparse-LASSO fit of the per-subject linear model.
 
\subsubsection{Evaluation metrics}
Performance is evaluated using the area under the receiver-operating-characteristic curve (AUROC), the area under the precision--recall curve (AUPRC), and balanced accuracy (BalAcc) at the Youden-$\mathrm{J}$ operating point. The Youden-$\mathrm{J}$ threshold is determined on the MIMS2 training set and then applied unchanged to the test sets.

\section{Results}
 
 
\subsection{RR-Driven T-amp Reconstruction}
\label{subsec:recon}

The trained models estimated per-beat T-amp from a $120$\,s look-back window, achieving a mean absolute error (MAE) of $0.037$--$0.050$\,mV across cohorts, measured on the interleaved held-out validation beats. Because each subject is modeled separately, these errors quantify within-subject fit rather than cross-subject transfer, and the held-out beats---excluded from fitting---ensure that performance reflects genuine predictive accuracy rather than within-recording overfitting.

\begin{figure*}[tb]
  \centering
  \includegraphics[trim={0 .3cm 0 0.2cm}, clip,width=0.85\linewidth]{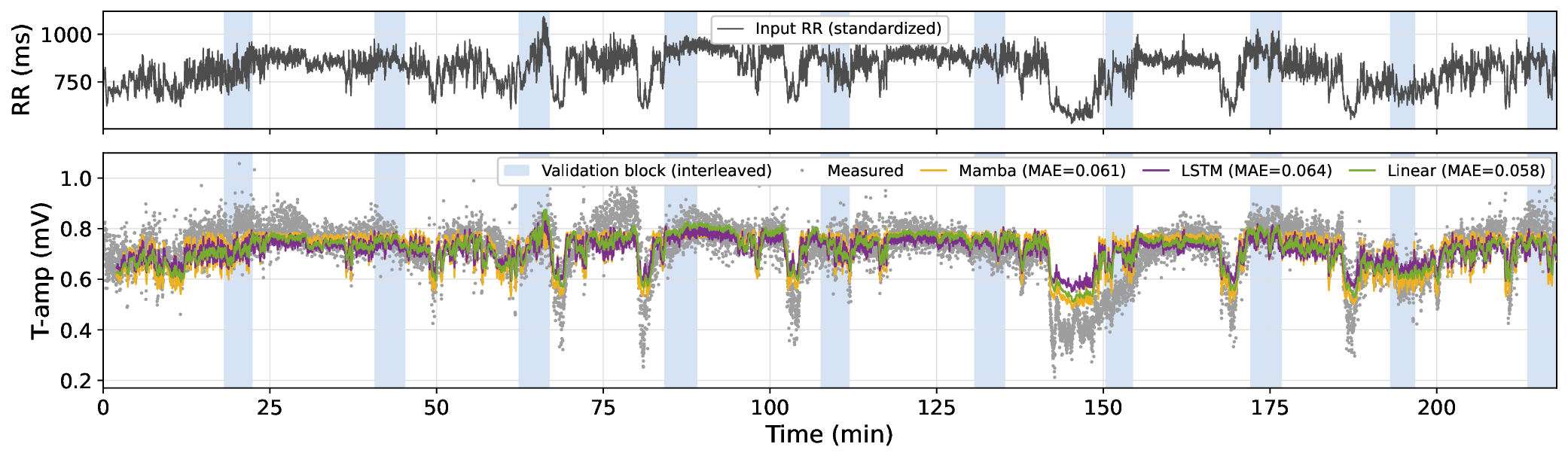}
  \caption{Per-beat T-amp (bottom, mV) and driving RR interval (top, ms) for MIMS2 participant~5079 ($120$\,s look-back). Measured T-amp (gray) is shown with the personalized Linear, LSTM, and Mamba predictions; shaded regions mark the interleaved held-out validation beats ($\approx$20\%), on which the per-model MAE in the legend is computed.}
  \label{fig:biorr_models}
\end{figure*}

Reconstruction quality is consistent across the $70\%$ MIMS2 training pool, the $30\%$ MIMS2 hold-out set, and the independent MIMS3 cohort. External errors are comparable to, and slightly lower than, internal errors. The linear, LSTM, and Mamba realizations perform nearly identically, with differences at most $0.003$\,mV MAE; full per-model results are reported in Appendix~\ref{app:results}, Table~\ref{tab:reconstruction}. Because all three reconstruct T-amp equally well, Fig.~\ref{fig:biorr_models} shows them together for a representative subject; all track the measured series, with per-model held-out MAE in the legend.

\subsection{Post-MI Classification via Dynamic-Response Features}
\label{subsec:classres}

Table~\ref{tab:mi_classification} compares the T-amp dynamic-response features generated by the Linear, LSTM, and Mamba models against the static average-T-amp baseline (Classical). All three dynamic-response models improve AUROC over the classical baseline on both test cohorts: from $64.4\%$ to $69.6$--$71.9\%$ on the MIMS2 hold-out and from $66.8\%$ to $72.8$--$76.2\%$ on the external MIMS3 cohort. These results indicate that the dynamics of T-amp adaptation carry information associated with prior-MI status beyond that captured by a single averaged value.
DeLong comparisons (Table~\ref{tab:delong}) confirmed significantly higher AUROC for all three dynamic-response models than the Classical baseline on the MIMS3 external test set ($p<0.05$), while pairwise differences among Linear, LSTM, and Mamba were not significant; no comparison reached significance on the smaller MIMS2 hold-out set.


The Linear, LSTM, and Mamba dynamic-response features perform comparably (Table~\ref{tab:mi_classification}), consistent with the Seq2Seq results, indicating that the observed benefit is not specific to a particular sequence-model architecture. For feature-attribution analysis, we report the Mamba-derived dynamic-response features, corresponding to the highest development-cohort cross-validation AUROC; this model-specific attribution is not interpreted as evidence of architectural superiority. To confirm that these gains are not driven by demographic imbalance, we performed a sex-stratified analysis (Appendix~\ref{app:sex}): the dynamic-response features retain their advantage within each sex stratum, indicating that the effect is robust to sex-based stratification; sex was therefore excluded as an input feature. 


\begin{table*}[t]
\centering
\small
\caption{Post-MI versus control classification using static average T-amp (Classical) and dynamic-response features from Linear, LSTM, and Mamba models. Values are percentages; BalAcc and F1 use the Youden-$\mathrm{J}$ operating point.}
\label{tab:mi_classification}
\resizebox{\linewidth}{!}{
\begin{tabular}{l cccc cccc cccc}
\toprule
& \multicolumn{4}{c}{MIMS2 train (grid-search CV)} 
& \multicolumn{4}{c}{MIMS2 heldout}
& \multicolumn{4}{c}{MIMS3 external test} \\
\cmidrule(lr){2-5}
\cmidrule(lr){6-9}
\cmidrule(lr){10-13}
Model/Features 
& AUROC & AUPRC & BalAcc & F1
& AUROC & AUPRC & BalAcc & F1
& AUROC & AUPRC & BalAcc & F1 \\
\midrule
Classical (T-amp avg.) 
& 69.0\,$\pm$\,7.1 & 85.2\,$\pm$\,4.9 & 63.5\,$\pm$\,7.2 & 60.1\,$\pm$\,6.6
& 64.4 & 86.8 & 52.3 & 51.0
& 66.8 & 86.5 & 54.9 & 54.9 \\

Linear
& 71.9\,$\pm$\,5.4 & 86.4\,$\pm$\,3.8 & 67.1\,$\pm$\,7.2 & 64.7\,$\pm$\,6.8
& \textbf{71.9} & \textbf{87.2} & \textbf{71.2} & \textbf{67.2}
& \textbf{76.2} & \textbf{90.2} & 67.6 & \textbf{68.4} \\

LSTM 
& 72.4\,$\pm$\,5.9 & 86.4\,$\pm$\,3.9 & \textbf{70.4\,$\pm$\,8.1} & \textbf{67.4\,$\pm$\,7.4}
& \textbf{71.9} & 86.2 & 66.4 & 64.5
& 75.6 & \textbf{90.2} & 65.9 & 66.7 \\

Mamba 
& \textbf{73.0\,$\pm$\,5.7} & \textbf{86.7\,$\pm$\,4.3} & 68.9\,$\pm$\,6.7 & 64.8\,$\pm$\,6.0
& 69.6 & 86.0 & 70.5 & 63.4
& 72.8 & 88.9 & \textbf{68.5} & 65.1 \\
\bottomrule
\end{tabular}
}
\end{table*}

\begin{table}[t]
\centering
\caption{Pairwise DeLong tests for AUROC differences between T-amp classifiers. $\Delta$AUROC is first-minus-second (percentage points); $p<0.05$ is shown in \textbf{bold}, indicating significant difference between the compared methods.}
\label{tab:delong}
\begin{tabular}{l cr cc}
\toprule
& \multicolumn{2}{c}{MIMS3 external test} & \multicolumn{2}{c}{MIMS2 heldout} \\
\cmidrule(lr){2-3}\cmidrule(lr){4-5}
Comparison & $\Delta$AUROC & $p$ & $\Delta$AUROC & $p$ \\
\midrule
Linear vs.\ Classical & $+9.4$ & $<\mathbf{0.001}$ & $+7.4$ & $0.094$ \\
LSTM vs.\ Classical   & $+8.8$ & $\mathbf{0.001}$ & $+7.5$ & $0.102$ \\
Mamba vs.\ Classical  & $+6.0$ & $\mathbf{0.019}$  & $+5.2$ & $0.241$ \\
\midrule
Linear vs.\ LSTM  & $+0.6$ & $0.539$ & $-0.1$ & $0.970$ \\
Linear vs.\ Mamba & $+3.4$ & $0.056$ & $+2.2$ & $0.354$ \\
Mamba vs.\ LSTM   & $-2.8$ & $0.071$ & $-2.3$ & $0.312$ \\
\bottomrule
\end{tabular}
\end{table}


\subsection{Feature Attribution along the Standardized Input}
\label{subsec:shap}

\begin{figure*}[tb]
  \centering
  \includegraphics[trim={0 0.2cm 0 0}, clip,width=0.9\linewidth]{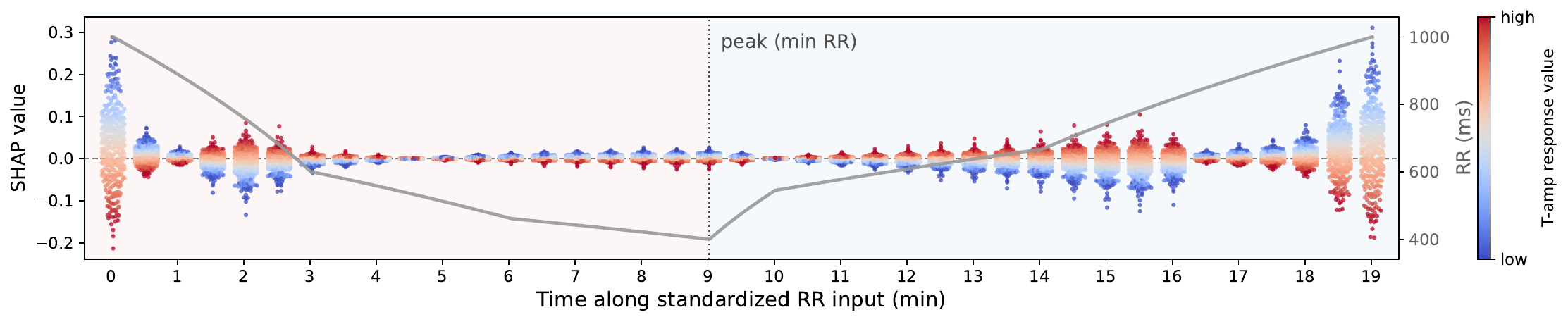}
\caption{SHAP attribution for the classifier using Mamba-derived dynamic-response features on the MIMS3 external test set ($n=388$). Features are ordered by time, not importance, along the standardized RR input (gray curve, right axis; light red/blue: rising/recovery). Positive/negative SHAP values shift predictions toward post-MI/control, respectively; point color denotes T-amp response value (red $=$ high, blue $=$ low). Attribution is strongest at rest and intermediate heart rates.}
  \label{fig:shap_input}
\end{figure*}

Fig.~\ref{fig:shap_input} shows SHAP attribution for the classifier using Mamba-derived dynamic-response features, ordered by sampling time along the standardized RR input. Positive SHAP values shift the prediction toward post-MI, whereas negative values shift it toward control; point color denotes the corresponding T-amp response value (red $=$ high, blue $=$ low). Attribution is strongest at the resting ($\approx60$--$70$\,bpm) and at intermediate heart rates ($\approx80$--$100$\,bpm), while remaining small near peak heart rate. At rest, higher T-amp values predominantly shift predictions toward control and lower values toward post-MI; at intermediate rates, this relationship reverses, with higher T-amp tending toward post-MI and lower T-amp toward control.

\section{Discussion}

 Our results suggest that the notion of heart-rate-dependent QT--RR adaptation extends to T-wave amplitude as well, supporting the interpretation of the beat-to-beat T-amp--RR relationship as a learnable, subject-specific dynamical system rather than a static heart-rate relationship. The use of T-wave amplitude is also methodologically advantageous because detection of T-amp in noise is more robust than end of T-wave detection, required for QT analysis~\cite{Fattahi2022}. 
 The trained models reconstruct per-beat T-amp with consistent fidelity across the development pool, held-out subset, and independent external cohort, indicating that this heart rate-adaptation pattern is reproducible rather than session-specific. The trained system's output in response to standardized RR-interval input sequences can be used as features to improve post-MI classification over the static average T-amp baseline (Table~\ref{tab:mi_classification}), demonstrating that T-amp \emph{dynamics} contain information associated with post-MI that is lost in memoryless summaries. Because T-amp, unlike QT interval, is not routinely heart rate-adjusted, its rate-adaptation behavior represents an informative and previously underused repolarization biomarker. Taken together, these findings suggest that the beat-to-beat T-amp--RR relationship is not a static curve, but a subject-specific dynamical system with memory. 

Across both reconstruction and post-MI classification, the Linear, LSTM, and Mamba models perform similarly, and DeLong tests reveal no significant pairwise differences in AUROC among them (Table~\ref{tab:delong}). This consistency suggests the proposed dynamic-biomarker framework is independent of a specific sequence-model architecture. The linear model offers a particularly interpretable and computationally compact implementation, while the comparable LSTM and Mamba results show that the benefit of dynamic T-amp characterization persists across substantially different model classes.
These results suggest that, within the $120$\,s look-back window used here, a linear finite-memory approximation captures much of the heart rate-dependent T-amp information required for the present reconstruction and classification tasks.
Feature attribution from the Mamba-derived dynamic responses provides a complementary physiological interpretation (Fig.~\ref{fig:shap_input}). Higher T-amp at rest is associated with control predictions, whereas at intermediate heart rates the direction reverses, such that lower T-amp is associated with control. This pattern is consistent with a larger rest-to-intermediate-rate T-amp excursion in controls and a narrower modulation range after MI. Such greater heart rate-dependent modulation may reflect greater repolarization adaptability, conceptually consistent with repolarization reserve~\cite{varro2011cardiac}; however, the present analysis does not directly measure repolarization reserve, and this interpretation should therefore be considered hypothesis-generating.

A sex-stratified analysis (Appendix~\ref{app:sex}) confirms that the advantage of the dynamic-response features persists between males and females rather than reflecting demographic imbalance of the data. It also highlights a cohort caveat: the external MIMS3 controls are exclusively female, so sex is confounded with outcome in that cohort; we therefore excluded sex as an input feature and report within-sex results where estimable.

\subsection{Limitations and Future Work}

This study has two limitations. First, we modeled only the heart rate-driven component of T-amp dynamics. This component is distinct from intrinsic beat-to-beat repolarization variability, including T-wave alternans~\cite{rosenbaum1994electrical, verrier2011microvolt,Koscova2026}, which is not explained solely by heart rate. Thus, the RR$ to $T-amp operator captures rate adaptation with memory but treats heart rate-independent variability as residual error. A more complete framework should model both components jointly. Second, the evaluation was retrospective and limited to two cohorts acquired under mental-stress protocols. External classification relied on a single train/test split, and although discrimination consistently outperformed the static baseline, it remained moderate.

Future work should relate the trained-model dynamics to established electrophysiological constructs, particularly \emph{repolarization reserve}~\cite{varro2011cardiac}. Linking model gain and memory to this concept could provide a mechanistic interpretation of the dynamic-response features. The standardized Bruce-inspired input should also be reconsidered as an \emph{RR-pattern design} problem, since the trained model acts as a simulator; the input RR trajectory could be optimized to maximize the separation between post-MI and control responses.

Beyond this methods-focused retrospective study, T-amp dynamics should be evaluated prospectively for clinical outcomes, including arrhythmic events and mortality. Further studies should validate the framework in recorded exercise and ambulatory data, extend it to additional repolarization descriptors and multiple ECG leads, and combine dynamic features with established clinical covariates. Together, these directions support system-identification-based repolarization analysis as a foundation for interpretable dynamic ECG biomarkers.

\section{Conclusion}
We introduced a system-identification framework for learning heart-rate adjustment of T-wave amplitude. In this framework, a personalized Seq2Seq model learns subject-wise RR-interval to T-amp dynamics. The trained model, when triggered by a standardized RR-interval sequence, serves as a memory-aware signature of each individual's T-wave amplitude adaptation to heart rate. We demonstrated the utility of these responses as features for downstream classification applications such as post-MI classification. These dynamic-response features were shown to improve post-MI classification over the conventional average-T-amp baseline. Comparable performance across Linear, LSTM, and Mamba indicates that the benefit arises from characterizing dynamic T-amp adaptation rather than from a specific model architecture, providing an interpretable alternative to static summaries that naturally extends to other heart rate-dependent ECG biomarkers.
 
\appendices
 
\section{RR-Driven T-amp Reconstruction}
\label{app:results}
 
Table~\ref{tab:reconstruction} reports the full per-model T-amp reconstruction accuracy referenced in Section~\ref{subsec:recon}, measured on the interleaved held-out validation beats. The Linear, LSTM, and Mamba realizations perform similarly across all three cohorts, with differences of at most $3$\,$\mu$V MAE, indicating that reconstruction fidelity is largely insensitive to the model architectures considered here.

\begin{table}[tb]
\centering
\caption{Per-beat T-amp reconstruction accuracy (MAE) of the trained RR$\,\to\,$T-amp models on interleaved held-out validation beats (look-back $120$\,s). Values are mean\,$\pm$\,SD across subjects (mV). \emph{MIMS2 (train)} and \emph{MIMS2 (hold-out)} are the $70\%$ development and $30\%$ held-out splits of MIMS2, and \emph{MIMS3} is the independent, subject-disjoint external cohort; lower is better, and the best per column is in \textbf{bold}.}
\label{tab:reconstruction}
\begin{tabular}{l c c c}
\toprule
Model & MIMS2 (train) & MIMS2 (hold-out) & MIMS3 \\
\midrule
Linear & \textbf{0.047}\,$\pm$\,0.024 & \textbf{0.047}\,$\pm$\,0.018 & \textbf{0.037}\,$\pm$\,0.014 \\
LSTM   & 0.050\,$\pm$\,0.027 & 0.049\,$\pm$\,0.019 & 0.038\,$\pm$\,0.015 \\
Mamba  & 0.048\,$\pm$\,0.025 & 0.048\,$\pm$\,0.018 & \textbf{0.037}\,$\pm$\,0.014 \\
\bottomrule
\end{tabular}
\end{table}

\section{Sex-stratified post-MI Analysis}
\label{app:sex}

Ventricular repolarization has been reported to be sex dependent~\cite{malik2013qtrr,rautaharju2014new}. We examined whether the performance of the dynamic-response features could be explained by demographic imbalance. Table~\ref{tab:sex_stratified_dr_linear} reports post-MI classification performance for the linear dynamic-response model in the full cohort and separately for female and male subjects. The advantage of the dynamic-response features is preserved within both sex strata, indicating that it reflects repolarization dynamics rather than differences in sex composition. This analysis also identifies a cohort limitation: the external MIMS3 control group contains only female subjects. Consequently, the male MIMS3 subset contains no controls, and AUROC and balanced accuracy cannot be estimated. To avoid this confounding effect, sex is not included as an input feature in the main analysis.

\begin{table}[t]
\centering
\caption{Sex-stratified post-MI classification using the linear dynamic-response features. Values are percentages; hyphen indicates metrics not estimable because the MIMS3 male subset contains no controls.}
\label{tab:sex_stratified_dr_linear}
\begin{tabular}{llccc}
\toprule
\textbf{Cohort/Split} & \textbf{Group} & \textbf{$\bm{n}$ Control/MI} & \textbf{AUROC} & \textbf{BalAcc} \\
\midrule
\multirow{3}{*}{MIMS3 test}
& All    & 94 / 294 & 76.2 & 67.6 \\
& Female & 94 / 124 & 71.7 & 66.3 \\
& Male   & 0 / 170  & --   & --   \\
\midrule
\multirow{3}{*}{MIMS2 heldout}
& All    & 31 / 91 & 71.9 & 71.2 \\
& Female & 17 / 46 & 69.9 & 69.0 \\
& Male   & 14 / 45 & 68.9 & 63.0 \\
\bottomrule
\end{tabular}
\end{table}

\section*{Acknowledgment}
This research was supported by the National Institutes of Health, National Heart, Lung, and Blood Institute (NIH/NHLBI) under grant R01~HL155711, and by the American Heart Association under awards 26BIPA1622629, 23IPA1054351, and 25EIA1429312.
 
\bibliographystyle{IEEEtran}
\balance
\bibliography{References}
 
\end{document}